\pdfoutput=1
\documentclass[10pt,twocolumn,letterpaper]{article}

\usepackage[pagenumbers]{cvpr}  

\usepackage{graphicx}
\usepackage{stfloats}   
\usepackage{amsmath,amssymb}
\usepackage{booktabs}
\usepackage{multirow}
\usepackage{capt-of}   
\usepackage[pagebackref,breaklinks,colorlinks]{hyperref}

\newcommand\blfootnote[1]{%
  \begingroup
  \renewcommand\thefootnote{}\footnotetext{#1}%
  \addtocounter{footnote}{-1}%
  \endgroup}

\graphicspath{{figures/}}
\newcommand{\nFrames}{768}
\newcommand{\nClips}{179}
\newcommand{\nTurn}{268}
\newcommand{\nPreturn}{150}
\newcommand{\nMild}{100}
\newcommand{\nStraight}{250}

\newcommand{\adeFull}{0.48}
\newcommand{\adeCV}{2.54}

\newcommand{\gainEarly}{+1.01}
\newcommand{\gainEarlyLo}{+0.87}
\newcommand{\gainEarlyHi}{+1.15}
\newcommand{\gainLate}{+5.60}
\newcommand{\gainLateLo}{+4.85}
\newcommand{\gainLateHi}{+6.38}
\newcommand{\gainTurnEarly}{+2.06}

\newcommand{\gainPreturnLate}{+2.99}
\newcommand{\gainPreturnLateLo}{+2.19}
\newcommand{\gainPreturnLateHi}{+3.73}

\newcommand{\gainStraightEarly}{+0.34}

\newcommand{\rowTurnEarly}{268 & 2.57 & 0.52 & 4.17 & +2.06 [+1.81, +2.32]}
\newcommand{\rowTurnLate}{268 & 13.04 & 2.77 & 20.55 & +10.27 [+8.95, +11.63]}
\newcommand{\rowPreturnEarly}{150 & 0.83 & 0.49 & 1.63 & +0.34 [+0.25, +0.44]}
\newcommand{\rowPreturnLate}{150 & 5.90 & 2.90 & 8.93 & +2.99 [+2.19, +3.73]}
\newcommand{\rowMildEarly}{100 & 1.37 & 0.52 & 2.30 & +0.85 [+0.73, +0.97]}
\newcommand{\rowMildLate}{100 & 8.33 & 3.21 & 12.23 & +5.12 [+4.24, +6.00]}
\newcommand{\rowStraightEarly}{250 & 0.76 & 0.42 & 1.43 & +0.34 [+0.27, +0.42]}
\newcommand{\rowStraightLate}{250 & 4.47 & 2.13 & 6.72 & +2.35 [+1.89, +2.81]}
\newcommand{\rowAllEarly}{768 & 1.49 & 0.48 & 2.54 & +1.01 [+0.87, +1.15]}
\newcommand{\rowAllLate}{768 & 8.24 & 2.64 & 12.69 & +5.60 [+4.85, +6.38]}
\newcommand{\preturnDegEarly}{0.83}
\newcommand{\preturnFullEarly}{0.49}
\newcommand{\preturnDegLate}{5.90}

\newcommand{\gainNatEarly}{+0.67}
\newcommand{\gainNatLate}{+3.94}
\newcommand{\naturalShares}{16/7/11/66}
\newcommand{\gainQlow}{+0.58}
\newcommand{\gainQhigh}{+1.49}
\newcommand{\rhoDispErr}{+0.33}
\newcommand{\rhoDispErrPartial}{+0.35}
\newcommand{\rhoDispErrFull}{+0.31}
\newcommand{\rhoDispGain}{+0.26}
\newcommand{\rhoSpeedGain}{-0.02}
\newcommand{\rhoEntropyGain}{+0.12}
\newcommand{\capDispQuarter}{37}
\newcommand{\capDispHalf}{65}
\newcommand{\capOracleQuarter}{66}
\newcommand{\capOracleHalf}{91}
\newcommand{\tauOp}{2.13}
\newcommand{\flagShare}{30}
\newcommand{\captureShare}{43}
\newcommand{\gainFlagged}{+1.55}
\newcommand{\gainFlaggedLo}{+1.18}
\newcommand{\gainFlaggedHi}{+1.91}
\newcommand{\gainUnflagged}{+0.89}
\newcommand{\gainUnflaggedLo}{+0.71}
\newcommand{\gainUnflaggedHi}{+1.09}
\newcommand{\thrTau}{2.81 & 2.13 & 1.61}
\newcommand{\thrFlag}{12 & 30 & 54}
\newcommand{\thrCap}{18 & 43 & 69}
\newcommand{\thrGainF}{+1.63 & +1.55 & +1.38}
\newcommand{\thrGainU}{+1.02 & +0.89 & +0.75}
\newcommand{\rhoMtwoGain}{+0.17}
\newcommand{\rhoMeightGain}{+0.26}
\newcommand{\tauTwo}{2.34}
\newcommand{\flagTwo}{29}
\newcommand{\capTwo}{37}
\newcommand{\gainFTwo}{+1.39}
\newcommand{\gainFTwoLo}{+1.10}
\newcommand{\gainFTwoHi}{+1.72}
\newcommand{\gainUTwo}{+0.97}
\newcommand{\gainUTwoLo}{+0.75}
\newcommand{\gainUTwoHi}{+1.21}

\newcommand{\defDisp}{43}
\newcommand{\defSpeed}{4}
\newcommand{\defEntropy}{14}
\newcommand{\dispPreturnMed}{1.63}
\newcommand{\dispStraightMed}{1.39}
\newcommand{\preturnAUC}{0.57}
\newcommand{\preturnPval}{$p=0.006$}
\newcommand{\doseLateOne}{8.24}

\newcommand{\wallOne}{3.3}
\newcommand{\doseLateTwo}{3.45}

\newcommand{\wallTwo}{5.4}
\newcommand{\doseLateThree}{6.38}

\newcommand{\wallThree}{7.4}
\newcommand{\doseLateFour}{2.64}

\newcommand{\wallFour}{9.5}
\newcommand{\closTele}{86}
\newcommand{\closTeleLo}{83}
\newcommand{\closTeleHi}{89}
\newcommand{\closCross}{34}
\newcommand{\closCrossLo}{25}
\newcommand{\closCrossHi}{44}

\newcommand{\capTeleQuarter}{34}

\newcommand{\rhoTeleGain}{+0.26}
\newcommand{\dispCondOne}{1.84}

\newcommand{\dispCondFour}{0.99}
\newcommand{\nDose}{768}
\newcommand{\nDD}{790}
\newcommand{\nDDLogs}{131}

\newcommand{\ddGainLidar}{+0.22}
\newcommand{\ddGainLidarLo}{+0.17}
\newcommand{\ddGainLidarHi}{+0.27}
\newcommand{\ddGainLidarLate}{+0.44}

\newcommand{\ddGainFcam}{+0.01}

\newcommand{\rhoMspreadErrDD}{-0.06}
\newcommand{\rhoMspreadGainDD}{-0.04}
\newcommand{\rhoDispErrDD}{+0.24}
\newcommand{\rhoDispGainDD}{+0.29}
\newcommand{\rhoDispErrPartialDD}{+0.26}
\newcommand{\rhoEntropyGainDD}{+0.12}
\newcommand{\capDispQuarterDD}{68}

\newcommand{\capMspreadQuarterDD}{32}

\newcommand{\flagDD}{26}
\newcommand{\captureDD}{78}

\newcommand{\rhoDispGainTurnDD}{+0.41}
\newcommand{\rhoDispGainTurnLateDD}{+0.39}
\newcommand{\rhoDispGainMtwoDD}{+0.26}

\newcommand{\auditNullShareNolidarDD}{97}
\newcommand{\auditNullShareNolidarDDLo}{89}
\newcommand{\auditNullShareNolidarDDHi}{107}
\newcommand{\auditGapNolidarDD}{0.06}
\newcommand{\auditNullShareFullDD}{97}

\newcommand{\auditGapFullDD}{0.04}
\newcommand{\nAskNav}{88}
\newcommand{\nAskTurn}{58}
\newcommand{\nAskStraight}{30}
\newcommand{\nAskPreturn}{60}
\newcommand{\askTurnNone}{2.79}
\newcommand{\askTurnCorr}{2.75}
\newcommand{\askTurnWrong}{2.87}
\newcommand{\askTurnDCorr}{+0.04}
\newcommand{\askTurnDCorrLo}{-0.03}
\newcommand{\askTurnDCorrHi}{+0.11}

\newcommand{\askStraightNone}{0.94}
\newcommand{\askStraightCorr}{0.95}
\newcommand{\askStraightWrong}{0.97}
\newcommand{\askStraightDCorr}{-0.00}
\newcommand{\askStraightDCorrLo}{-0.11}
\newcommand{\askStraightDCorrHi}{+0.09}

\newcommand{\pAskLateCOneNone}{6.82}
\newcommand{\pAskLateCOneCorr}{6.73}
\newcommand{\pAskLateCOneWrong}{6.67}
\newcommand{\pAskLateCFourNone}{4.08}
\newcommand{\pAskLateCFourCorr}{3.62}
\newcommand{\pAskLateCFourWrong}{3.67}
\newcommand{\pAskDCorrCFour}{+0.46}
\newcommand{\pAskDCorrCFourLo}{+0.11}
\newcommand{\pAskDCorrCFourHi}{+0.82}
\newcommand{\pAskDWrongCFour}{+0.41}
\newcommand{\pAskDWrongCFourLo}{+0.13}
\newcommand{\pAskDWrongCFourHi}{+0.70}
\newcommand{\pAskDCorrCOne}{+0.09}
\newcommand{\pAskDCorrCOneLo}{-0.37}
\newcommand{\pAskDCorrCOneHi}{+0.60}
\newcommand{\pAskDWrongCOne}{+0.15}
\newcommand{\pAskDWrongCOneLo}{-0.30}
\newcommand{\pAskDWrongCOneHi}{+0.61}
\newcommand{\askAliveCorr}{0.84}
\newcommand{\askAliveWrong}{0.91}
\newcommand{\askPullCorrCFour}{+0.38}
\newcommand{\askPullCorrCFourLo}{+0.02}
\newcommand{\askPullCorrCFourHi}{+0.71}
\newcommand{\askPullWrongCFour}{+0.19}
\newcommand{\askPullWrongCFourLo}{-0.15}
\newcommand{\askPullWrongCFourHi}{+0.57}
\newcommand{\askPullCorrCOne}{+0.26}
\newcommand{\askPullCorrCOneLo}{-0.11}
\newcommand{\askPullCorrCOneHi}{+0.67}
\newcommand{\askPullWrongCOne}{+0.34}
\newcommand{\askPullWrongCOneLo}{-0.21}
\newcommand{\askPullWrongCOneHi}{+0.95}

\newcommand{\askMetContentCFour}{+0.41}
\newcommand{\askMetContentCFourLo}{-0.05}
\newcommand{\askMetContentCFourHi}{+0.90}
\newcommand{\askWrapperCFour}{-0.11}
\newcommand{\askWrapperCFourLo}{-0.40}
\newcommand{\askWrapperCFourHi}{+0.21}
\newcommand{\askMetPullCorrCFour}{+0.87}
\newcommand{\askMetPullCorrCFourLo}{+0.16}
\newcommand{\askMetPullCorrCFourHi}{+1.89}
\newcommand{\askMetPullWrongCFour}{-0.21}
\newcommand{\askMetPullWrongCFourLo}{-1.00}
\newcommand{\askMetPullWrongCFourHi}{+0.34}
\newcommand{\askMetPullDiffCFour}{+1.08}
\newcommand{\askMetPullDiffCFourLo}{+0.12}
\newcommand{\askMetPullDiffCFourHi}{+2.69}

\newcommand{\cocInstrWrongCFour}{13}
\newcommand{\cocGtWrongCFour}{35}
\newcommand{\navMedianDistCFour}{28}
\newcommand{\askMetCorrCOne}{+0.11}
\newcommand{\askMetCorrCOneLo}{-0.40}
\newcommand{\askMetCorrCOneHi}{+0.63}
\newcommand{\askMetWrongCOne}{-0.11}
\newcommand{\askMetWrongCOneLo}{-0.80}
\newcommand{\askMetWrongCOneHi}{+0.47}

\newcommand{\askMetPullCorrCOne}{+0.54}
\newcommand{\askMetPullCorrCOneLo}{+0.08}
\newcommand{\askMetPullCorrCOneHi}{+1.02}

\newcommand{\askMetPullDiffCOne}{+0.63}
\newcommand{\askMetPullDiffCOneLo}{+0.13}
\newcommand{\askMetPullDiffCOneHi}{+1.16}

\providecommand{\rhoDispGainTurnDD}{--}
\providecommand{\rhoDispGainTurnLateDD}{--}
\providecommand{\rhoDispGainMtwoDD}{--}

\providecommand{\auditNullShareNolidarDD}{--}
\providecommand{\auditNullShareNolidarDDLo}{--}
\providecommand{\auditNullShareNolidarDDHi}{--}
\providecommand{\auditNullShareFullDD}{--}

\providecommand{\auditGapNolidarDD}{--}
\providecommand{\auditGapFullDD}{--}
\providecommand{\nAskNav}{--}
\providecommand{\nAskTurn}{--}
\providecommand{\nAskStraight}{--}
\providecommand{\nAskPreturn}{--}
\providecommand{\askTurnNone}{--}\providecommand{\askTurnCorr}{--}
\providecommand{\askTurnWrong}{--}
\providecommand{\askTurnDCorr}{--}\providecommand{\askTurnDCorrLo}{--}
\providecommand{\askTurnDCorrHi}{--}

\providecommand{\askStraightNone}{--}\providecommand{\askStraightCorr}{--}
\providecommand{\askStraightWrong}{--}
\providecommand{\askStraightDCorr}{--}\providecommand{\askStraightDCorrLo}{--}
\providecommand{\askStraightDCorrHi}{--}

\providecommand{\pAskLateCOneNone}{--}\providecommand{\pAskLateCOneCorr}{--}
\providecommand{\pAskLateCOneWrong}{--}
\providecommand{\pAskLateCFourNone}{--}\providecommand{\pAskLateCFourCorr}{--}
\providecommand{\pAskLateCFourWrong}{--}
\providecommand{\pAskDCorrCFour}{--}\providecommand{\pAskDCorrCFourLo}{--}
\providecommand{\pAskDCorrCFourHi}{--}
\providecommand{\pAskDWrongCFour}{--}\providecommand{\pAskDWrongCFourLo}{--}
\providecommand{\pAskDWrongCFourHi}{--}
\providecommand{\pAskDCorrCOne}{--}\providecommand{\pAskDCorrCOneLo}{--}
\providecommand{\pAskDCorrCOneHi}{--}
\providecommand{\pAskDWrongCOne}{--}\providecommand{\pAskDWrongCOneLo}{--}
\providecommand{\pAskDWrongCOneHi}{--}
\providecommand{\askAliveCorr}{--}\providecommand{\askAliveWrong}{--}
\providecommand{\askPullCorrCFour}{--}\providecommand{\askPullCorrCFourLo}{--}
\providecommand{\askPullCorrCFourHi}{--}
\providecommand{\askPullWrongCFour}{--}\providecommand{\askPullWrongCFourLo}{--}
\providecommand{\askPullWrongCFourHi}{--}
\providecommand{\askPullCorrCOne}{--}\providecommand{\askPullCorrCOneLo}{--}
\providecommand{\askPullCorrCOneHi}{--}
\providecommand{\askPullWrongCOne}{--}\providecommand{\askPullWrongCOneLo}{--}
\providecommand{\askPullWrongCOneHi}{--}

\providecommand{\askMetContentCFour}{--}\providecommand{\askMetContentCFourLo}{--}
\providecommand{\askMetContentCFourHi}{--}
\providecommand{\askWrapperCFour}{--}\providecommand{\askWrapperCFourLo}{--}
\providecommand{\askWrapperCFourHi}{--}
\providecommand{\askMetPullCorrCFour}{--}\providecommand{\askMetPullCorrCFourLo}{--}
\providecommand{\askMetPullCorrCFourHi}{--}
\providecommand{\askMetPullWrongCFour}{--}\providecommand{\askMetPullWrongCFourLo}{--}
\providecommand{\askMetPullWrongCFourHi}{--}
\providecommand{\askMetCorrCOne}{--}\providecommand{\askMetCorrCOneLo}{--}
\providecommand{\askMetCorrCOneHi}{--}
\providecommand{\askMetWrongCOne}{--}\providecommand{\askMetWrongCOneLo}{--}
\providecommand{\askMetWrongCOneHi}{--}

\providecommand{\askMetPullCorrCOne}{--}\providecommand{\askMetPullCorrCOneLo}{--}
\providecommand{\askMetPullCorrCOneHi}{--}

\providecommand{\cocInstrWrongCFour}{--}
\providecommand{\cocGtWrongCFour}{--}

\providecommand{\navMedianDistCFour}{--}
\providecommand{\askMetPullDiffCFour}{--}\providecommand{\askMetPullDiffCFourLo}{--}
\providecommand{\askMetPullDiffCFourHi}{--}
\providecommand{\askMetPullDiffCOne}{--}\providecommand{\askMetPullDiffCOneLo}{--}
\providecommand{\askMetPullDiffCOneHi}{--}
\providecommand{\tauTwo}{--}\providecommand{\flagTwo}{--}
\providecommand{\capTwo}{--}
\providecommand{\gainFTwo}{--}\providecommand{\gainFTwoLo}{--}
\providecommand{\gainFTwoHi}{--}
\providecommand{\gainUTwo}{--}\providecommand{\gainUTwoLo}{--}
\providecommand{\gainUTwoHi}{--}

\newcommand{\degr}{1-cam}
\newcommand{\full}{4-cam}

\begin{document}

\title{Look or Wait: Dispersion-Gated Sensor Acquisition \\
       for Driving Vision--Language--Action Models}

\author{Cigdem Kokenoz$^{1}$, Alkim Domeke$^{2}$, Christopher Salas$^{2}$, \\
Long Cheng$^{2}$, Mert D. Pes\'e$^{2}$, and Bing Li$^{1}$}

\twocolumn[{%
\renewcommand\twocolumn[1][]{#1}%
\maketitle
\begin{center}
  \vspace{-6mm}
  \includegraphics[width=0.75\textwidth]{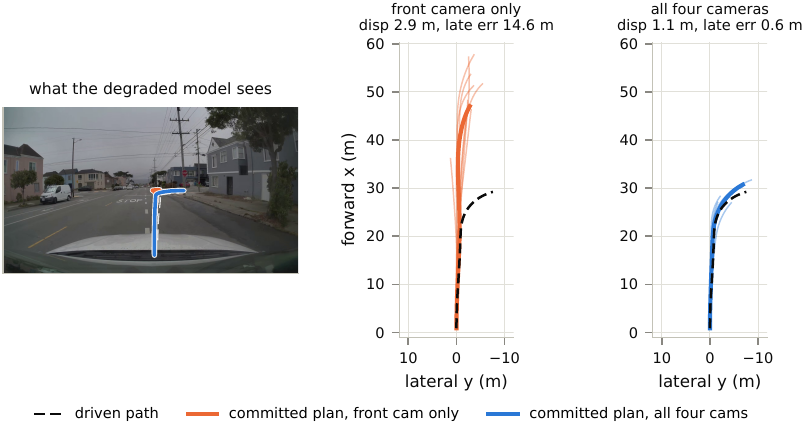}
  \captionof{figure}{\textbf{One pre-turn moment, two information
  budgets.} Left: the degraded model's input (front-wide camera) with
  the driven path and both committed plans projected in. Middle
  (bird's-eye view): on the front camera alone, 8 sampled plans (thin)
  disagree, high \emph{dispersion}, and the plan committed from the
  other 8 (thick) misses the driven path (dashed). Right: with all four
  cameras the samples collapse onto the turn and the plan recovers.
  Dispersion is measurable \emph{before} acting; it is the gate we
  study.}
  \label{fig:teaser}
\end{center}
}]
\blfootnote{DISTRIBUTION STATEMENT A. Approved for public release;
  distribution is unlimited. [OPSEC 11315].}
\blfootnote{$^{1}$Department of Automotive Engineering, Clemson
  University, Greenville, SC, USA. Corresponding author:
  {\tt\small ckokeno@clemson.edu}.}
\blfootnote{$^{2}$School of Computing, Clemson University, Clemson,
  SC, USA.}
\blfootnote{Preprint; under review. Code will be released at
  {\tt\small https://github.com/cigdemkknz/look-or-wait}.}

\begin{abstract}
Driving vision--language--action (VLA) models commit to a trajectory
from whatever sensors they are given, with no native signal that the
stream is not enough. We ask whether that signal is already in the
model: can its own sampling disagreement (\emph{dispersion}, measured
before acting) tell it when its sensors are insufficient, when to look
or to wait, and which sensor to acquire? On a 10B driving VLA
restricted to its forward camera, split-half dispersion predicts the
committed plan's error across \nFrames{} held-out scenes
($\rho=\rhoDispErr$) and, more usefully, \emph{where restoring the
cameras pays}: the camera gain grows from \gainQlow{} to
\gainQhigh{}\,m across dispersion quartiles. A calibrated threshold
transfers to unseen clips, turning cameras on for \flagShare\% of
frames while capturing \captureShare\% of the benefit; the same
statistic drives deferral, closing \defDisp\% of the oracle
risk--coverage gap; and a camera dose--response localizes the need to
seeing \emph{further} rather than wider: one added tele camera closes
\closTele\% of the late-horizon gap, two side cameras \closCross\%.
The loop replicates with LiDAR on a truncated-diffusion planner
(NAVSIM), where dispersion beats the planner's own mode-based
uncertainty, and two audits confirm the signal is information, not an
order-statistics artifact. One statistic, read before acting, prices
when to look, when to wait, and which sensor to turn on.
\end{abstract}

\section{Introduction}
\label{sec:intro}

A driving VLA answers every query. Given four cameras it plans; given one
camera it still plans, with the same confidence interface (a trajectory)
and no native channel that says \emph{this scene did not contain enough
information for this decision}. Deployment, however, is full of moments
where the information budget is a choice: how many camera streams to feed
an expensive backbone, when to run the high-resolution pass, when to slow
down and let the scene resolve. Spending the full budget everywhere is
safe but wasteful; spending it nowhere is cheap but blind. The useful
skill is knowing \emph{when} it matters.
We study whether the model itself already carries the needed signal. Our
instrument is deliberately simple: sample $K{=}16$ trajectories, split
them in half, measure \emph{dispersion} (mean pairwise endpoint
distance) on one half, and commit the mean of the other half, so that the
predictor and the outcome never share samples. We run this on the model's
\emph{own} training distribution (its native dataset), where it is
demonstrably healthy (\adeFull{}\,m vs.\ a \adeCV{}\,m constant-velocity
baseline at 1--3\,s), degrade it by withholding three of its four cameras,
and then measure what restoring them buys, as a full rig and as partial
rigs, frame by frame, across \nFrames{} scenes stratified over turning,
\emph{pre-turn}, mild-curve and straight driving.

The headline is that the loop closes autonomously. (i)~Dispersion of the
half-blind model predicts its own committed error. (ii)~It predicts where
the withheld sensors pay: restoring cameras is worth \gainEarly{}\,m per
frame at 1--3\,s (\gainLate{}\,m at 4--6\,s), and that gain is 2.5$\times$
larger in the top dispersion quartile than the bottom
(Fig.~\ref{fig:quartile}). (iii)~A threshold calibrated on half the clips
transfers to unseen clips (Table~\ref{tab:threshold}). (iv)~The same
statistic ranks frames for deferral. No human, no oracle, no extra model:
the trigger is the policy's own sampling noise, and the response is
hardware the car already carries.

Two further results are, we believe, as useful as the positive ones.
First, the natural alternative acquisition channel, \emph{asking} for
route information in language, fails a controlled test: a correct
instruction helps the fully-sighted model, but a deliberately wrong one
helps \emph{by the same amount}; the text conditions the output without
its content being used (Sec.~\ref{sec:ask}). Second, the standard
best-of-$K$ evaluation (minADE) would have hidden everything above: a
noise model matched per-frame to the sampler's own spread reproduces
92--97\% of the best-of-$K$ gap on both models, so
``the good sample existed'' is mostly
an order statistic, not information (Sec.~\ref{sec:audit}). We therefore
score the \emph{committed} plan and argue the community should too when
the question is deployment behavior rather than coverage.

\noindent\textbf{Contributions.}
(1)~A measurement protocol (split-half dispersion vs.\ committed error,
clip-clustered inference, on native data) for asking whether a VLA knows
when it needs more information.
(2)~Evidence that it does: dispersion predicts error and locates the value
of sensor acquisition; a calibrated threshold and budget curves make it a
deployable policy (``look''), the same signal drives deferral (``wait''),
and a camera dose--response identifies \emph{which} sensor carries the
value (far-field detail: one tele camera closes \closTele\% of the gap,
and three cameras can be worse than two); the loop replicates on a
truncated-diffusion planner whose acquired sensor is LiDAR
(Sec.~\ref{sec:dd}).
(3)~A controlled study of language-based acquisition (``ask''): content
reaches the sighted model only in its trained prompt format and never
informs the half-blind one; sign-flipped controls in both formats.
(4)~An order-statistics audit of best-of-$K$ scoring, replicated across
two datasets and both sensor configurations of each model, with a
practical recommendation.

\section{Related work}
\label{sec:related}

\paragraph{End-to-end driving and driving VLAs.}
Planning-oriented end-to-end stacks map sensors to trajectories through a
single differentiable pipeline \cite{hu2023uniad,jiang2023vad}, and recent
heads sample or score many candidate futures: probabilistic planning
vocabularies \cite{chen2024vadv2}, multi-target distillation
\cite{li2024hydramdp}, and truncated-diffusion decoders
\cite{liao2025diffusiondrive}. A parallel line conditions driving on
large language or vision--language models: GPT-Driver
\cite{mao2023gptdriver} and DriveVLM \cite{tian2024drivevlm} plan through
an L(V)LM, EMMA \cite{hwang2024emma}, Senna \cite{jiang2024senna}, ORION
\cite{fu2025orion} and OpenDriveVLA \cite{zhou2025opendrivevla} scale the
recipe end-to-end, and Alpamayo \cite{nvidia2025alpamayo} couples a
reasoning VLM to a trajectory expert (see \cite{jiang2025vla4ad} for a
survey). Throughout this line, capability is reported on a fixed sensor
suite \cite{caesar2020nuscenes,dauner2024navsim}: the model answers every
query, and the trajectory interface carries no native signal of \emph{this
input is not enough}. That missing channel is our measurement target.

\paragraph{Best-of-$K$ evaluation.}
Multi-sample planners inherit the minADE$_K$/best-of-$K$ convention from
trajectory forecasting
\cite{chai2019multipath,phan2020covernet,salzmann2020trajectronpp}, while
benchmark design has responded to open-loop pathologies by moving toward
closed-loop-style scores \cite{dauner2024navsim}. We add an orthogonal
caution: on a modern VLA, a noise model matched per-frame to the
sampler's own spread reproduces nearly all of the best-of-$K$ gap
(Sec.~\ref{sec:audit}), so minADE gains should be read against an
order-statistics null, and deployment questions should score the
committed plan.

\paragraph{Sampling-based uncertainty.}
Ensembles and MC-dropout estimate predictive uncertainty by resampling
\cite{lakshminarayanan2017simple,gal2016dropout,kendall2017uncertainties},
and calibration is known to degrade under distribution shift
\cite{ovadia2019can}. In LLMs, agreement among sampled generations serves
as a confidence proxy \cite{wang2023selfconsistency}, and semantic
dispersion across samples predicts hallucination
\cite{kuhn2023semantic,farquhar2024detecting}. Driving work has begun to
consume uncertainty inside the planner: UncAD propagates online-map
uncertainty into planning \cite{yang2025uncad}, SUPER-AD plans over
semantic-uncertainty maps \cite{ryu2025superad}, and VADv2 scores a
probabilistic action vocabulary \cite{chen2024vadv2}. We use the same
primitive, disagreement among samples, but ask a different question:
not whether uncertainty is calibrated, but whether it \emph{localizes the
value of acquiring a specific missing input}, measured against
ground-truth interventions on the sensor set, with a split-half design
that keeps predictor and outcome on disjoint samples.

\paragraph{Selective prediction and conformal methods.}
Abstention and risk--coverage analysis are classical
\cite{elyaniv2010foundations,geifman2017selective,geifman2019selectivenet};
conformal prediction gives distribution-free guarantees
\cite{angelopoulos2021gentle} and has reached robot help-seeking and
planning in dynamic environments \cite{ren2023knowno,lindemann2023safe}.
These frameworks decide \emph{whether to act}; ours is the next question:
\emph{which} additional information to buy when not acting is also an
option. Our deferral results (Sec.~\ref{sec:wait}) connect the two, since
the statistic that triggers acquisition also ranks frames for abstention,
and its threshold is a natural candidate for conformal calibration.

\paragraph{Active perception and sensor selection.}
Choosing observations to reduce task uncertainty is the active-perception
program \cite{bajcsy1988active,bajcsy2018revisiting}; in decision-theoretic
terms, the expected value of information \cite{howard1966information}. Modern
driving work approaches missing sensors mostly from the robustness side:
architectures that tolerate sensor failure \cite{ge2023metabev} and
benchmarks that quantify degradation under camera corruption or dropout
\cite{xie2024robobev}. Robustness helps the degraded model survive; it
does not say when paying for the missing stream is worth it. Uncertainty
has also been used to pick \emph{training} data for driving models
\cite{lu2024activead}; our question is runtime acquisition for a fixed
model. We bring that question to foundation-model driving policies with
a controlled withhold-and-restore design, and show the gating signal can
come from the policy itself rather than from a separate estimator.

\paragraph{Test-time compute.}
Adaptive computation spends inference effort where inputs are hard
\cite{graves2016adaptive}, and test-time scaling allocates extra samples
or search to difficult queries \cite{snell2025scaling}. For robot VLAs,
repeated sampling plus verification improves action selection
\cite{kwok2025robomonkey,jang2025verifierfree}. Sampling is our cost
model too ($K$ plans cost $K$ reasoning rollouts), but we spend it on a
different product: the \emph{disagreement} itself, read as a meter for
buying sensors or time rather than for picking a better sample. Two
samples already carry most of the triggering signal
(Sec.~\ref{sec:mink}).

\paragraph{Reasoning faithfulness.}
Our instruction experiments echo findings that generated rationales and
prompts can steer outputs without their content being used
\cite{turpin2023language,lanham2023measuring}; we provide a
driving-domain, outcome-grounded instance with a sign-flipped control
(Sec.~\ref{sec:ask}).

\section{Measurement protocol}
\label{sec:protocol}

\paragraph{Model and data.}
We study Alpamayo~1.5 \cite{nvidia2025alpamayo}, a 10B driving VLA (an
8.2B reasoning VLM feeding a trajectory expert) that consumes four cameras
$\times$ four frames and 1.5\,s of ego history, reasons in text, and emits
a 6.4\,s trajectory; $K$ samples require $K$ reasoning rollouts. All
experiments use its native dataset (PhysicalAI-AV validation clips), so
the policy is evaluated in-distribution and demonstrably healthy;
acquisition value measured on a model that is struggling for unrelated,
out-of-distribution reasons would conflate two deficits and be
uninterpretable. From the ego-motion logs we mine decision
moments (Appendix~\ref{app:mining}) and retain \nFrames{} frames in
\nClips{} clips, each pair of
moments $\geq$2\,s apart: \nTurn{} \emph{turning} ($|y_{3s}|{>}4$\,m),
\nPreturn{} \emph{pre-turn} ($|y_{3s}|{<}2$\,m, $|y_{6s}|{>}5$\,m: the
turn is coming but kinematics do not show it), \nMild{} mild-curve, and
\nStraight{} straight; these strata partition the moving population, whose
natural mix is \naturalShares\% respectively.

\paragraph{Split-half scoring.}
Per frame and sensor condition we draw $K{=}16$ trajectory samples
$\{\tau_i\}$ at the model's shipped decoding settings and split them into
halves $A$ and $B$. The trigger is computed only from $A$:
\begin{equation}
  \mathrm{disp} \;=\; \tbinom{8}{2}^{-1}\!\!\sum_{i<j\in A}
  \bigl\lVert \tau_i(t_h) - \tau_j(t_h) \bigr\rVert ,
  \label{eq:disp}
\end{equation}
with $t_h{=}3$\,s (we also report the 6\,s variant). The \emph{committed}
plan is $\mu = \mathrm{mean}_{i\in B}\,\tau_i$, and error is the mean
displacement of $\mu$ from the driven path over an \emph{early} window
(1--3\,s) and a \emph{late} window (4--6\,s). Predictor and outcome thus
never share samples. We commit the mean rather than best-of-$K$ for the
reasons audited in Sec.~\ref{sec:audit} (the mean also matched or beat the
medoid).

\paragraph{Conditions.}
\degr{}: front-wide camera only (the degraded policy whose dispersion
gates everything); \full{}: the model's full four-camera rig. The
\emph{camera gain} of a frame is $\mathrm{ADE}_{\text{1cam}} -
\mathrm{ADE}_{\text{4cam}}$ per window. Withhold-then-restore is a
simulated acquisition: it measures the value of information the vehicle
already carries, under the clean counterfactual that both conditions see
the identical instant. Sec.~\ref{sec:dose} reruns the same frames under
the two intermediate rigs (\degr{}$+$tele and \degr{}$+$both cross
cameras), so the headline comparison sits on a four-point camera
dose--response. A constant-velocity extrapolation provides the
no-learning floor.

\paragraph{Statistics.}
Frames within a clip share scenery, so every confidence interval is a
cluster bootstrap over \emph{clips}; correlations are Spearman, with a
rank-partial variant controlling ego speed. Thresholds are calibrated on
half the clips and evaluated only on the other half. All samples are
archived so every analysis reruns without a GPU; scripts were validated
on synthetic worlds with planted ground truth before touching model
outputs (Appendix~\ref{app:repro}).

\section{Results: when does looking help?}
\label{sec:results}

\subsection{The value of acquiring the cameras}
\label{sec:value}

\begin{figure}[t]
  \centering
  \includegraphics[width=0.88\linewidth]{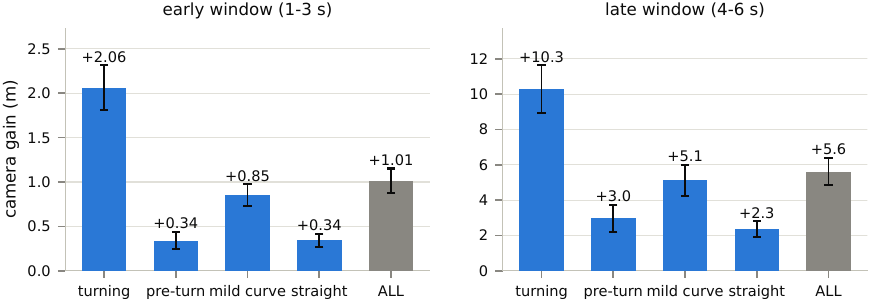}
  \caption{\textbf{Camera gain by stratum} (clip-clustered 95\% CIs).}
  \label{fig:gain}
\end{figure}

Table~\ref{tab:headline} and Fig.~\ref{fig:gain} give the headline.
Restoring the withheld cameras is worth \gainEarly{}\,m per frame
(95\% CI [\gainEarlyLo, \gainEarlyHi]) in the early window and
\gainLate{}\,m [\gainLateLo, \gainLateHi] in the late window;
reweighted to the natural scene mix, \gainNatEarly{} and
\gainNatLate{}\,m. The gain concentrates where lateral information
matters: \gainTurnEarly{}\,m at turns vs.\ \gainStraightEarly{}\,m on
straights (early). The pre-turn stratum isolates the anticipatory case:
with kinematics still straight, the half-blind model's early error looks
almost healthy (\preturnDegEarly{} vs.\ \preturnFullEarly{}\,m) while its
late plan is off by \preturnDegLate{}\,m, and the cameras recover
\gainPreturnLate{}\,m of it [\gainPreturnLateLo, \gainPreturnLateHi].
Looking \emph{before} committing is where acquisition pays most.

\begin{table}[t]
  \centering\small
  \setlength{\tabcolsep}{3.5pt}
  \begin{tabular}{llrrrrl}
    \toprule
    & stratum & $n$ & \degr & \full & CV & gain [95\% CI] \\
    \midrule
    \multirow{5}{*}{\rotatebox{90}{1--3\,s}}
      & turning   & \rowTurnEarly \\
      & pre-turn  & \rowPreturnEarly \\
      & mild      & \rowMildEarly \\
      & straight  & \rowStraightEarly \\
      & all       & \rowAllEarly \\
    \midrule
    \multirow{5}{*}{\rotatebox{90}{4--6\,s}}
      & turning   & \rowTurnLate \\
      & pre-turn  & \rowPreturnLate \\
      & mild      & \rowMildLate \\
      & straight  & \rowStraightLate \\
      & all       & \rowAllLate \\
    \bottomrule
  \end{tabular}
  \caption{\textbf{Committed-plan error (m) by sensor condition} and the
  camera gain, per stratum and window. CIs are clip-clustered. CV =
  constant velocity.}
  \label{tab:headline}
\end{table}

\subsection{Which camera? The dose--response}
\label{sec:dose}

\begin{figure*}[t]
  \centering
  \includegraphics[width=0.78\textwidth]{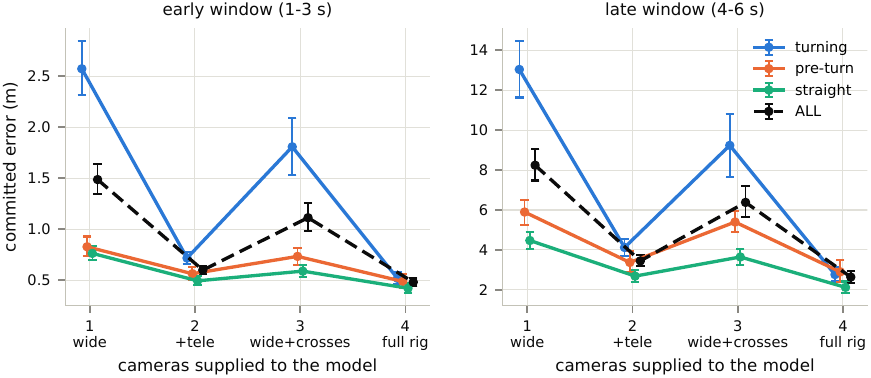}
  \caption{\textbf{The camera dose--response} (clip-clustered 95\% CIs).
  Committed error vs.\ cameras supplied, per stratum. Error is not
  monotone in camera count: the forward tele camera (2) recovers most of
  the full rig's benefit, while substituting the lateral cameras (3)
  gives much of it back.}
  \label{fig:dose}
\end{figure*}

Restoring all three withheld cameras conflates two kinds of information:
the two \emph{cross} cameras add lateral field of view, the \emph{tele}
camera adds forward detail. Rerunning the identical protocol on the same
\nDose{} frames with each partial rig separates them
(Fig.~\ref{fig:dose}), and the result inverted the expectation the probe
was designed around: late-window error falls from \doseLateOne{}\,m
(1~camera) to \doseLateTwo{}\,m with the tele alone, \emph{rises} to
\doseLateThree{}\,m when the two cross cameras are added instead, and
reaches \doseLateFour{}\,m with the full rig. At turn-relevant frames the
tele closes \closTele\% [\closTeleLo\%, \closTeleHi\%] of the
1$\to$4-camera gap; the crosses close \closCross\% [\closCrossLo\%,
\closCrossHi\%] (clip-clustered CIs, disjoint). At 4--6\,s
horizons, 30--80\,m of travel, the missing information is
\emph{far-field detail}, where the wide lens spends few pixels: the model
needed to see further, not wider. And camera \emph{count} is not
monotone: \emph{which} sensor matters more than how many.

\begin{figure*}[t]
  \centering
  \includegraphics[width=0.78\textwidth]{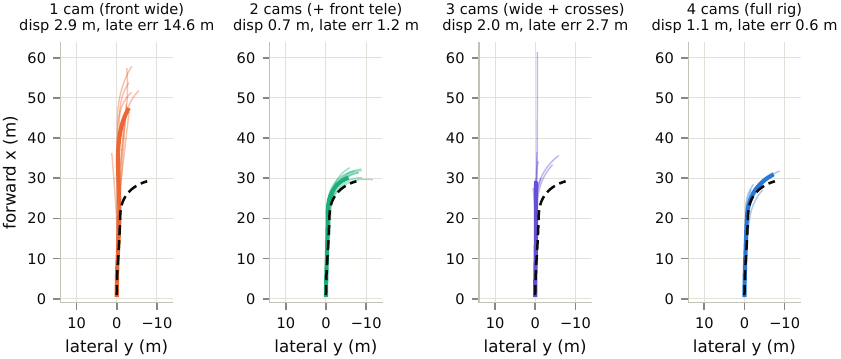}
  \caption{\textbf{One scene under all four rigs} (the teaser scene).
  Sample fans and committed plans in bird's-eye view as cameras are
  added. The +tele rig alone collapses the fan onto the driven turn; the
  wide+crosses rig does not. Seeing \emph{further} beats seeing
  \emph{wider} here.}
  \label{fig:dose_scene}
\end{figure*}

Two readings are compatible with this measurement and we do not
adjudicate between them: the tele stream may carry the decisive
information, or front-only configurations may simply sit closer to the
model's training distribution than a wide-plus-crosses rig. Either way
the deployable consequence stands and sharpens
Sec.~\ref{sec:threshold}'s policy: the single cheapest acquisition
(+tele, \wallTwo{}\,s per inference vs.\ \wallFour{}\,s for the full
rig) recovers \closTele\% of what full instrumentation would, and
dispersion still locates where it pays ($\rho = \rhoTeleGain$; a
top-25\% dispersion budget captures \capTeleQuarter\% of the tele gain).
Dispersion itself falls as sensors are added (\dispCondOne{} $\to$
\dispCondFour{}\,m from one camera to four), though not in lockstep with
accuracy: the 3-camera rig is more confident yet less accurate than the
2-camera one. This is why we use dispersion to rank frames
\emph{within} a configuration, never to compare configurations.
Fig.~\ref{fig:dose_scene} makes the finding concrete on one scene: the
tele rig alone collapses the sample fan onto the driven turn; the
wide-plus-crosses rig does not.

\subsection{Dispersion is the trigger}
\label{sec:trigger}

\begin{figure}[t]
  \centering
  \includegraphics[width=0.84\linewidth]{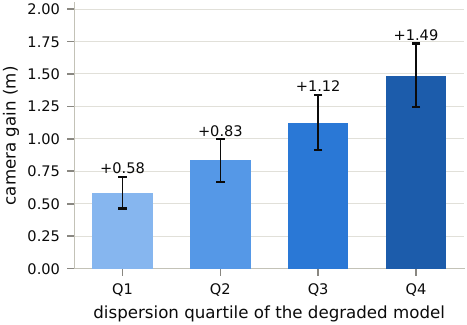}
  \caption{\textbf{Camera gain by dispersion quartile} of the degraded
  model (clip-clustered 95\% CIs).}
  \label{fig:quartile}
\end{figure}

\begin{figure*}[t]
  \centering
  \includegraphics[width=0.78\textwidth]{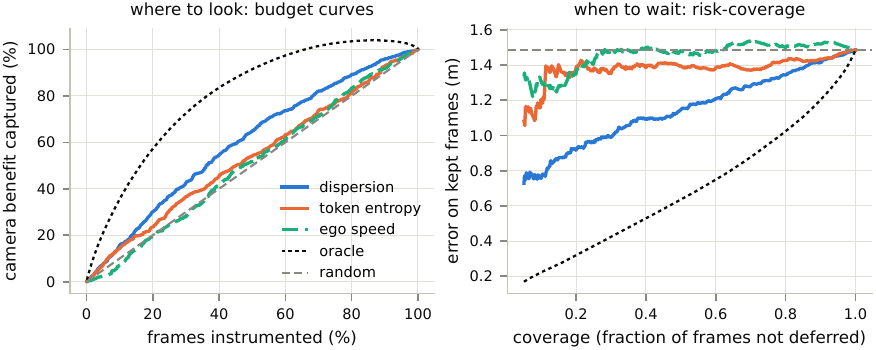}
  \caption{\textbf{The two uses of one signal.} (a)~\emph{Look}: share of
  the total camera benefit captured when only the top-$x$\% of frames by
  each trigger receive the full rig. (b)~\emph{Wait}: risk--coverage on
  the degraded model when the highest-trigger frames are deferred first.}
  \label{fig:policy}
\end{figure*}

Dispersion of the degraded model predicts its own committed error:
$\rho=\rhoDispErr$ pooled ($\rhoDispErrPartial$ partial given speed),
positive within every stratum, and $\rho=\rhoDispErrFull$ for the
\emph{full} rig's own dispersion against its own error: the signal is a
property of the model, not of degradation. It also predicts where the
cameras pay (Fig.~\ref{fig:quartile}): $\rho(\mathrm{disp},
\mathrm{gain})=\rhoDispGain$, with the per-frame gain rising from
\gainQlow{}\,m in the lowest dispersion quartile to \gainQhigh{}\,m in the
highest. The competing cheap signals do not work: ego speed is
uncorrelated with gain ($\rho=\rhoSpeedGain$) and reasoning-token entropy
is weak ($\rho=\rhoEntropyGain$). Fig.~\ref{fig:policy}a gives the budget
view: instrumenting the top-25\% of frames by dispersion captures
\capDispQuarter\% of the total benefit (random: $\approx$25\% by
construction; oracle: \capOracleQuarter\%), and the top half captures
\capDispHalf\% (oracle \capOracleHalf\%). Dispersion is the best
available trigger; the distance to the oracle is the open problem we
hand to future triggers, not a gap we paper over.

\subsection{A threshold that transfers}
\label{sec:threshold}

A policy needs a number, not a correlation. We calibrate
$\tau$ as the 75th dispersion percentile on half the clips and evaluate
on the held-out half (Table~\ref{tab:threshold}): the rule
\emph{look iff $\mathrm{disp}>\tauOp$\,m} fires on \flagShare\% of unseen
frames, captures \captureShare\% of the available benefit, and the gain
per flagged frame (\gainFlagged{}\,m [\gainFlaggedLo, \gainFlaggedHi]) is
$\sim$1.7$\times$ the unflagged rate (\gainUnflagged{}\,m
[\gainUnflaggedLo, \gainUnflaggedHi]); the intervals are disjoint. The
deployed probe uses $m{=}2$ samples (Sec.~\ref{sec:mink}), and a
two-sample dispersion is a noisier draw of the same statistic, so its
threshold is calibrated separately on the same split: $\tau_2 =
\tauTwo{}$\,m flags \flagTwo\% of held-out frames and captures
\capTwo\% of the benefit (gain if flagged \gainFTwo{}\,m [\gainFTwoLo,
\gainFTwoHi], if not \gainUTwo{}\,m [\gainUTwoLo, \gainUTwoHi]). An
$m{=}8$ threshold must not be reused at $m{=}2$: the quantiles of the
noisier estimator differ even though its mean does not.

\begin{table}[t]
  \centering\small
  \begin{tabular}{lccc}
    \toprule
    & budget 10\% & budget 25\% & budget 50\% \\
    \midrule
    $\tau$ (m)            & \thrTau \\
    flagged (\%)          & \thrFlag \\
    benefit captured (\%) & \thrCap \\
    gain if flagged (m)   & \thrGainF \\
    gain if not (m)       & \thrGainU \\
    \bottomrule
  \end{tabular}
  \caption{\textbf{Threshold transfer.} $\tau$ set on calibration clips,
  all numbers from held-out test clips.}
  \label{tab:threshold}
\end{table}

\medskip
\noindent\fbox{\parbox{0.955\linewidth}{\small
\textbf{Deployment recipe} (every constant calibrated on held-out data):
\begin{enumerate}\itemsep1pt\parskip0pt
  \item Drive on the cheap rig. Per decision moment, draw $m{=}2$ extra
        plan samples (Sec.~\ref{sec:mink} prices larger $m$).
  \item $\mathrm{disp}$ = distance between their $t_h{=}3$\,s endpoints.
  \item If $\mathrm{disp} > \tau_m$, the threshold calibrated for the
        $m$ in use ($\tau_2{=}\tauTwo{}$\,m at the 25\% budget):
        \emph{look}. Switch on the tele or full rig for this frame.
  \item If acquisition is unavailable: \emph{wait}. Defer, slow down, or
        hand over; the same ranking applies (Sec.~\ref{sec:wait}).
  \item Otherwise commit the mean plan.
\end{enumerate}}}
\medskip

\subsection{How few samples carry the signal?}
\label{sec:mink}

\begin{figure}[t]
  \centering
  \includegraphics[width=0.84\linewidth]{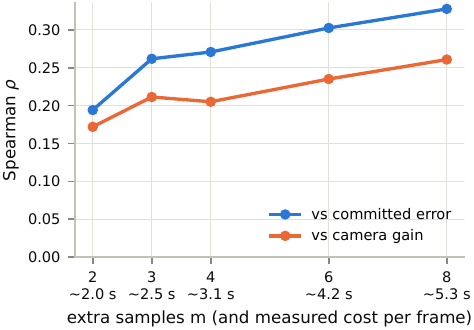}
  \caption{\textbf{Trigger quality vs.\ sample count $m$} (dispersion from
  the first $m$ of half $A$), with measured per-frame cost.}
  \label{fig:mink}
\end{figure}

The model generates a separate reasoning rollout per sample, so $K{=}16$
costs $\sim$7$\times$ a single pass with the full rig
(\wallFour{}\,s vs.\ 1.4\,s at $K{=}1$; 
Fig.~\ref{fig:mink} gives the per-sample cost model). The
trigger must be cheap to be credible. Dispersion from only $m{=}2$ extra
samples already correlates with gain at $\rho=\rhoMtwoGain$
($p<10^{-5}$), rising to \rhoMeightGain{} at $m{=}8$
(Fig.~\ref{fig:mink}). Two samples cost $\approx$40\% extra latency and
buy roughly two-thirds of the trigger quality; we report the full curve
rather than a single operating point. (An earlier 117-frame pilot
suggested $m{=}2$ was as good as $m{=}8$; at $n{=}\nFrames$ it is not,
and we flag the correction.)

\subsection{The same signal decides when to wait}
\label{sec:wait}

If acquisition is impossible, the fallback is deferral: slow down, hand
over, or wait for the scene to resolve. Ranking frames by dispersion and
deferring the top closes \defDisp\% of the random-to-oracle risk--coverage
gap on the degraded model (Fig.~\ref{fig:policy}b); speed closes
\defSpeed\% and token entropy \defEntropy\%. One statistic, computed once,
prices both actions of the title.

\paragraph{Does the model sense the turn before the kinematics show it?}
On pre-turn frames (selected purely from \emph{future} ego motion), the
degraded model's dispersion is elevated relative to straight frames,
weakly but reliably (median \dispPreturnMed{} vs.\
\dispStraightMed{}\,m; AUC \preturnAUC, \preturnPval). The sampler
carries a faint advance signal of upcoming ambiguity before the
kinematics show it; we report it without building on it.

\section{``Ask'': language steers only what the model already sees}
\label{sec:ask}

Language is the obvious third acquisition channel: if the model is unsure
of the route, tell it. We tested oracle route instructions
(none/correct/wrong) at committed turns and at pre-turn moments, in both
sensor conditions and in \emph{two prompt formats}: plain sentences
(``Turn left at the intersection.'') and the release's trained
navigation format (``Turn left in \navMedianDistCFour{}\,m'', the median
mined distance), the latter built with the release's own direction-swap
utility and prompt scaffold. Full tables
and a chain-of-causation analysis are in Appendix~\ref{app:ask}. Three
regimes emerge. (i)~\emph{The half-blind model never benefits}: no
instruction condition improves its late window (release format, correct:
\askMetCorrCOne{}\,m [\askMetCorrCOneLo, \askMetCorrCOneHi]), even
though a correct instruction demonstrably steers it toward the correct
side (signed endpoint pull \askMetPullCorrCOne{}\,m
[\askMetPullCorrCOneLo, \askMetPullCorrCOneHi]). Language supplies
intent, not geometry. (ii)~\emph{Plain-format text is a pure
conditioning cue}: with full sight, a correct plain instruction improves
the late window by \pAskDCorrCFour{}\,m, but a \emph{deliberately wrong}
one improves it by \pAskDWrongCFour{}\,m [\pAskDWrongCFourLo,
\pAskDWrongCFourHi]. Out-of-format text sharpens the output without its
content steering it, an outcome-grounded instance of prompt
unfaithfulness \cite{turpin2023language}; a sign-flipped control is the
minimum bar for prompt-mediated ``tool use'' claims.
(iii)~\emph{In the trained format, content does reach the
sighted model}: correct pulls the committed endpoint
\askMetPullCorrCFour{}\,m toward the ground-truth side and wrong
\askMetPullWrongCFour{}\,m; the paired per-frame difference,
\askMetPullDiffCFour{}\,m [\askMetPullDiffCFourLo,
\askMetPullDiffCFourHi], is the content signal, and the error gap is
\askMetContentCFour{}\,m [\askMetContentCFourLo,
\askMetContentCFourHi]. Prompt syntax gates the semantic channel. For
acquisition the verdict is unchanged: the best case, a correct in-format
instruction to the half-blind model, buys \askMetCorrCOne{}\,m where
restoring the cameras buys \gainPreturnLate{}\,m on the same frames. It
is also why the title lost its third verb.

\section{Best-of-$K$ is mostly order statistics}
\label{sec:audit}

Multi-sample driving models typically report minADE$_K$: the error of the
best of $K$ samples. On our frames, best-of-8 looks dramatically better
than the committed mean, but \emph{so does a noise model}. For each
frame we fit a Gaussian matched to that frame's own sample spread
(anisotropy included; median endpoint eigenvalue ratio 4--15$\times$) and
replay the best-of-$K$ computation. The matched null reproduces
\textbf{92\%} of the real best-of-8 gap in the degraded condition and
\textbf{96\%} with the full rig, 
two configurations whose gaps differ by $2.4\times$.
The same construction, replayed on the second architecture and dataset
(DiffusionDrive's archived NAVSIM samples; Appendix~\ref{app:audit}),
attributes \auditNullShareNolidarDD\%
[\auditNullShareNolidarDDLo, \auditNullShareNolidarDDHi] of the
camera-only best-of-$K$ gap and \auditNullShareFullDD\% of the full-input
gap to order statistics.
Genuine multimodality exists but
is rare: 5--7\% of frames by a per-axis split test with a Monte-Carlo
null, and an \emph{oracle} choosing the best mode recovers $\leq$4\% of
the best-of-16 gap; the mean matches or beats the medoid.
The practical readings: (i)~minADE improvements should be benchmarked
against a spread-matched null before being read as capability;
(ii)~scoring the committed plan, as we do throughout, is the right
instrument for deployment questions; (iii)~the rarity of true modes is
precisely why a disambiguating signal (dispersion) plus acquisition
outperforms trying to pick the lucky sample.

\begin{table}[t]
  \centering\small
  \begin{tabular}{lcc}
    \toprule
    & \degr & \full \\
    \midrule
    real best-of-8 gap (m)        & 0.492 & 0.202 \\ 
    matched-null gap (m)          & 0.452 & 0.194 \\ 
    explained by null             & 92\%  & 96\%  \\ 
    multimodal frames             & 6.6\% & 5.3\% \\ 
    oracle mode choice recovers   & 4\%   & 0\%   \\ 
    \bottomrule
  \end{tabular}
  \caption{\textbf{The best-of-$K$ audit at $n{=}768$.} A per-frame
  spread-matched Gaussian explains almost all of the best-of-$K$
  improvement.}
  \label{tab:audit}
\end{table}

\section{A second model, a different sensor, the same signal}
\label{sec:dd}

Is any of this Alpamayo-specific? We rerun the protocol on
DiffusionDrive~\cite{liao2025diffusiondrive}, a truncated-diffusion
planner with a different architecture (an anchored diffusion head, no
language), different inputs (three stitched front cameras and LiDAR), and
its own native benchmark (NAVSIM navtest~\cite{dauner2024navsim}):
\nDD{} scenes from \nDDLogs{} logs, stratified over commanded turns,
unannounced turns and straight driving; $K{=}16$ samples per scene drawn
in one batched forward; split-half scoring at the model's 4\,s horizon;
CIs clustered by log. The withholding arms are LiDAR (restoring it is
the acquisition) and the side-camera crops of the stitched image.

\begin{figure*}[!t]
  \centering
  \includegraphics[width=0.75\textwidth]{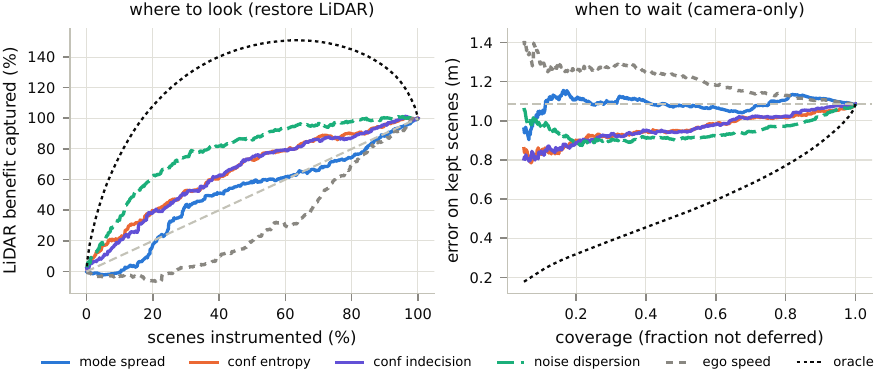}
  \caption{\textbf{DiffusionDrive, camera-only configuration.} (a)~Share
  of the LiDAR benefit captured per instrumentation budget, by trigger.
  (b)~Deferral risk--coverage.}
  \label{fig:dd}
\end{figure*}

The acquisition result repeats Sec.~\ref{sec:dose}'s lesson that the
\emph{valuable sensor is model-specific}: restoring LiDAR is worth
\ddGainLidar{}\,m [\ddGainLidarLo, \ddGainLidarHi] per scene
(\ddGainLidarLate{}\,m at 3--4\,s), concentrated at commanded turns,
while restoring the side crops is worth \ddGainFcam{}\,m, a null. We
pre-registered this architecture's ``native'' uncertainty carriers (the
spread of its 20 anchor modes and its confidence entropy) as the
expected triggers, keeping sampling dispersion only as a baseline: the
truncated diffusion anneals its noise almost entirely away, leaving a
dispersion of $\sim$7\,cm. The data overruled us
(Table~\ref{tab:xmodel}): mode spread carries no signal
($\rho = \rhoMspreadErrDD$ against the model's own error), confidence
entropy is weak ($\rho_{\mathrm{gain}} = \rhoEntropyGainDD$), and
sampling dispersion wins again: $\rho = \rhoDispErrDD{}$ with the
degraded model's error (\rhoDispErrPartialDD{} given speed),
$\rho = \rhoDispGainDD{}$ with the LiDAR gain, a top-25\% budget
capturing \capDispQuarterDD\% of the benefit (Fig.~\ref{fig:dd}), and a
threshold calibrated on half the logs transferring to unseen logs
(flags \flagDD\% of scenes, captures \captureDD\% of the gain, with
flagged scenes gaining $\sim$$10\times$ the unflagged rate). The
signal's usefulness is relative, not absolute: a seven-centimetre
disagreement, ranked across scenes, prices a half-metre sensor gap.
Here too the trigger concentrates where decisions are:
$\rho(\mathrm{disp},\mathrm{gain}) = \rhoDispGainTurnDD$ within
commanded turns (\rhoDispGainTurnLateDD{} in the late window). And the
$m$-curve of Sec.~\ref{sec:mink} is nearly flat here: a two-sample probe
already gives $\rho_{\mathrm{gain}} = \rhoDispGainMtwoDD$ against
\rhoDispGainDD{} at $m{=}8$, so the cheapest possible probe carries
almost the whole signal on this architecture.

\begin{table}[t]
  \centering\small
  \setlength{\tabcolsep}{4pt}
  \begin{tabular}{llccc}
    \toprule
    model & trigger & $\rho_{\mathrm{err}}$ & $\rho_{\mathrm{gain}}$ &
    cap@25\% \\
    \midrule
    Alpamayo 1.5 & sampling dispersion & \rhoDispErr & \rhoDispGain &
    \capDispQuarter\% \\
    DiffusionDrive & sampling dispersion & \rhoDispErrDD &
    \rhoDispGainDD & \capDispQuarterDD\% \\
    DiffusionDrive & mode spread$^{\dagger}$ & \rhoMspreadErrDD &
    \rhoMspreadGainDD & \capMspreadQuarterDD\% \\
    \bottomrule
  \end{tabular}
  \caption{\textbf{Cross-model summary.} Different architecture, dataset
  and acquired sensor (cameras vs.\ LiDAR); disagreement among $K$
  sampled plans prices the missing information in both.
  $^{\dagger}$the architecture-native candidate we pre-registered for
  DiffusionDrive, overruled by the data.}
  \label{tab:xmodel}
\end{table}

\section{Limitations}
\label{sec:limits}

\textbf{Simulated acquisition.} Withhold-then-restore measures the value
of information under a clean counterfactual; a deployed system would face
switching latency and cold-start effects we do not model. Relatedly, the
dose--response (Sec.~\ref{sec:dose}) cannot separate information content
from training-configuration familiarity; we report both readings.
\textbf{Two models.} Sec.~\ref{sec:dd} replicates the trigger on a
second architecture with a different acquired sensor, and the full-rig
correlation (\rhoDispErrFull{}) says the signal is not an artifact of
our degradations; still, two models sample a large design space, and
withholding measures what the shipped model \emph{recovers}, not what a
model trained for the degraded configuration could achieve.
\textbf{Trigger headroom.} Dispersion captures \capDispHalf\% of the
benefit at a 50\% budget against an oracle's \capOracleHalf\%; better
triggers plausibly exist, and the archived samples make the search
cheap. \textbf{Scope.} Within-stratum correlations are modest;
dispersion ranks frames across the traffic mix, and we claim no more.
The error metric is open-loop displacement; closed-loop effects are
future work.

\section{Conclusion}

A driving VLA's own sampling disagreement, measured in a way that cannot
peek at the outcome, tells it when its sensor stream is not enough;
restoring the withheld sensors exactly then recovers most of what a
permanent full rig would, a single well-chosen camera recovers
\closTele\% of it, and the same statistic prices a missing LiDAR on a
second architecture. Look when dispersed, look \emph{far} before wide,
wait when you cannot look, and do not ask: instructions steer what the
model already sees, never informing what it cannot. The
measurement protocol and the audit code will be released at the
repository linked on page~1; the archived samples, which rerun every
number in this paper without a GPU, will be shared as the dataset
license permits.

\section*{Acknowledgments}
This work was supported by the Virtual Prototyping of Autonomy
Enabled Ground Systems (VIPR-GS), a US Army Center of Excellence for
modeling and simulation of ground vehicles, under Cooperative
Agreement W56HZV-21-2-0001 with the US Army DEVCOM Ground Vehicle
Systems Center (GVSC).

\section*{LLM Usage Statement}
Large language model assistants were used throughout this work: to draft
and edit text, to write and debug experiment and analysis code, and to
prepare figures and tables via generated scripts. All quantitative
results in the paper were produced by deterministic scripts whose
outputs the authors verified, and the authors reviewed and take full
responsibility for all content.

{\small\bibliographystyle{ieeenat_fullname}\bibliography{refs}}

@inproceedings{caesar2020nuscenes,
  title     = {nu{S}cenes: A Multimodal Dataset for Autonomous Driving},
  author    = {Caesar, Holger and Bankiti, Varun and Lang, Alex H. and
               Vora, Sourabh and Liong, Venice Erin and Xu, Qiang and
               Krishnan, Anush and Pan, Yu and Baldan, Giancarlo and
               Beijbom, Oscar},
  booktitle = {CVPR},
  year      = {2020}
}

@inproceedings{dauner2024navsim,
  title     = {{NAVSIM}: Data-Driven Non-Reactive Autonomous Vehicle
               Simulation and Benchmarking},
  author    = {Dauner, Daniel and Hallgarten, Marcel and Li, Tianyu and
               Weng, Xinshuo and others},
  booktitle = {NeurIPS},
  year      = {2024}
}

@inproceedings{hu2023uniad,
  title     = {Planning-Oriented Autonomous Driving},
  author    = {Hu, Yihan and Yang, Jiazhi and Chen, Li and Li, Keyu and
               Sima, Chonghao and others},
  booktitle = {CVPR},
  year      = {2023}
}

@inproceedings{jiang2023vad,
  title     = {{VAD}: Vectorized Scene Representation for Efficient
               Autonomous Driving},
  author    = {Jiang, Bo and Chen, Shaoyu and Xu, Qing and Liao, Bencheng
               and others},
  booktitle = {ICCV},
  year      = {2023}
}

@misc{chen2024vadv2,
  title     = {{VAD}v2: End-to-End Vectorized Autonomous Driving via
               Probabilistic Planning},
  author    = {Chen, Shaoyu and Jiang, Bo and Gao, Hao and Liao, Bencheng
               and others},
  howpublished = {arXiv:2402.13243},
  year      = {2024}
}

@misc{li2024hydramdp,
  title     = {Hydra-{MDP}: End-to-End Multimodal Planning with
               Multi-Target Hydra-Distillation},
  author    = {Li, Zhenxin and Li, Kailin and Wang, Shihao and Lan,
               Shiyi and others},
  howpublished = {arXiv:2406.06978},
  year      = {2024}
}

@inproceedings{liao2025diffusiondrive,
  title     = {Diffusion{D}rive: Truncated Diffusion Model for End-to-End
               Autonomous Driving},
  author    = {Liao, Bencheng and Chen, Shaoyu and Yin, Haoran and others},
  booktitle = {CVPR},
  year      = {2025}
}

@misc{mao2023gptdriver,
  title     = {{GPT}-{D}river: Learning to Drive with {GPT}},
  author    = {Mao, Jiageng and Qian, Yuxi and Zhao, Hang and Wang, Yue},
  howpublished = {arXiv:2310.01415},
  year      = {2023}
}

@inproceedings{tian2024drivevlm,
  title     = {Drive{VLM}: The Convergence of Autonomous Driving and Large
               Vision-Language Models},
  author    = {Tian, Xiaoyu and Gu, Junru and Li, Bailin and others},
  booktitle = {CoRL},
  year      = {2024}
}

@misc{hwang2024emma,
  title     = {{EMMA}: End-to-End Multimodal Model for Autonomous Driving},
  author    = {Hwang, Jyh-Jing and Xu, Runsheng and Lin, Hubert and others},
  howpublished = {arXiv:2410.23262},
  year      = {2024}
}

@misc{jiang2024senna,
  title     = {Senna: Bridging Large Vision-Language Models and End-to-End
               Autonomous Driving},
  author    = {Jiang, Bo and Chen, Shaoyu and others},
  howpublished = {arXiv:2410.22313},
  year      = {2024}
}

@inproceedings{fu2025orion,
  title     = {{ORION}: A Holistic End-to-End Autonomous Driving Framework
               by Vision-Language Instructed Action Generation},
  author    = {Fu, Haoyu and others},
  booktitle = {ICCV},
  year      = {2025}
}

@inproceedings{zhou2025opendrivevla,
  title     = {Open{D}rive{VLA}: Towards End-to-End Autonomous Driving with
               Large Vision Language Action Model},
  author    = {Zhou, Xingcheng and others},
  booktitle = {AAAI},
  year      = {2026}
}

@misc{nvidia2025alpamayo,
  title     = {Alpamayo-{R}1: Bridging Reasoning and Action Prediction for
               Generalizable Autonomous Driving in the Long Tail},
  author    = {{NVIDIA}},
  howpublished = {arXiv:2511.00088},
  year      = {2025}
}

@inproceedings{jiang2025vla4ad,
  title     = {A Survey on Vision-Language-Action Models for Autonomous
               Driving},
  author    = {Jiang, Sicong and others},
  booktitle = {ICCV Workshops},
  year      = {2025}
}

@inproceedings{chai2019multipath,
  title     = {Multi{P}ath: Multiple Probabilistic Anchor Trajectory
               Hypotheses for Behavior Prediction},
  author    = {Chai, Yuning and Sapp, Benjamin and Bansal, Mayank and
               Anguelov, Dragomir},
  booktitle = {CoRL},
  year      = {2019}
}

@inproceedings{phan2020covernet,
  title     = {Cover{N}et: Multimodal Behavior Prediction Using Trajectory Sets},
  author    = {Phan-Minh, Tung and Grigore, Elena Corina and Boulton,
               Freddy A. and Beijbom, Oscar and Wolff, Eric M.},
  booktitle = {CVPR},
  year      = {2020}
}

@inproceedings{salzmann2020trajectronpp,
  title     = {Trajectron++: Dynamically-Feasible Trajectory Forecasting
               with Heterogeneous Data},
  author    = {Salzmann, Tim and Ivanovic, Boris and Chakravarty, Punarjay
               and Pavone, Marco},
  booktitle = {ECCV},
  year      = {2020}
}

@inproceedings{lakshminarayanan2017simple,
  title     = {Simple and Scalable Predictive Uncertainty Estimation using
               Deep Ensembles},
  author    = {Lakshminarayanan, Balaji and Pritzel, Alexander and
               Blundell, Charles},
  booktitle = {NeurIPS},
  year      = {2017}
}

@inproceedings{gal2016dropout,
  title     = {Dropout as a Bayesian Approximation: Representing Model
               Uncertainty in Deep Learning},
  author    = {Gal, Yarin and Ghahramani, Zoubin},
  booktitle = {ICML},
  year      = {2016}
}

@inproceedings{kendall2017uncertainties,
  title     = {What Uncertainties Do We Need in Bayesian Deep Learning for
               Computer Vision?},
  author    = {Kendall, Alex and Gal, Yarin},
  booktitle = {NeurIPS},
  year      = {2017}
}

@inproceedings{ovadia2019can,
  title     = {Can You Trust Your Model's Uncertainty? Evaluating
               Predictive Uncertainty Under Dataset Shift},
  author    = {Ovadia, Yaniv and Fertig, Emily and Ren, Jie and others},
  booktitle = {NeurIPS},
  year      = {2019}
}

@inproceedings{wang2023selfconsistency,
  title     = {Self-Consistency Improves Chain of Thought Reasoning in
               Language Models},
  author    = {Wang, Xuezhi and Wei, Jason and Schuurmans, Dale and others},
  booktitle = {ICLR},
  year      = {2023}
}

@inproceedings{kuhn2023semantic,
  title     = {Semantic Uncertainty: Linguistic Invariances for Uncertainty
               Estimation in Natural Language Generation},
  author    = {Kuhn, Lorenz and Gal, Yarin and Farquhar, Sebastian},
  booktitle = {ICLR},
  year      = {2023}
}

@article{farquhar2024detecting,
  title     = {Detecting Hallucinations in Large Language Models Using
               Semantic Entropy},
  author    = {Farquhar, Sebastian and Kossen, Jannik and Kuhn, Lorenz and
               Gal, Yarin},
  journal   = {Nature},
  volume    = {630},
  pages     = {625--630},
  year      = {2024}
}

@inproceedings{yang2025uncad,
  title     = {Unc{AD}: Towards Safe End-to-End Autonomous Driving via
               Online Map Uncertainty},
  author    = {Yang, Pengxuan and Zheng, Yupeng and Zhang, Qichao and Zhu,
               Kefei and Xing, Zebin and Lin, Qiao and Liu, Yun-Fu and Su,
               Zhiguo and Zhao, Dongbin},
  booktitle = {ICRA},
  year      = {2025}
}

@misc{ryu2025superad,
  title     = {{SUPER}-{AD}: Semantic Uncertainty-Aware Planning for
               End-to-End Robust Autonomous Driving},
  author    = {Ryu, Wonjeong and Yu, Seungjun and Moon, Seokha and Choi,
               Hojun and Park, Junsung and Kim, Jinkyu and Shim, Hyunjung},
  howpublished = {arXiv:2511.22865},
  year      = {2025}
}

@article{elyaniv2010foundations,
  title     = {On the Foundations of Noise-free Selective Classification},
  author    = {El-Yaniv, Ran and Wiener, Yair},
  journal   = {JMLR},
  year      = {2010}
}

@inproceedings{geifman2017selective,
  title     = {Selective Classification for Deep Neural Networks},
  author    = {Geifman, Yonatan and El-Yaniv, Ran},
  booktitle = {NeurIPS},
  year      = {2017}
}

@inproceedings{geifman2019selectivenet,
  title     = {Selective{N}et: A Deep Neural Network with an Integrated
               Reject Option},
  author    = {Geifman, Yonatan and El-Yaniv, Ran},
  booktitle = {ICML},
  year      = {2019}
}

@misc{angelopoulos2021gentle,
  title     = {A Gentle Introduction to Conformal Prediction and
               Distribution-Free Uncertainty Quantification},
  author    = {Angelopoulos, Anastasios N. and Bates, Stephen},
  howpublished = {arXiv:2107.07511},
  year      = {2021}
}

@inproceedings{ren2023knowno,
  title     = {Robots That Ask For Help: Uncertainty Alignment for Large
               Language Model Planners},
  author    = {Ren, Allen Z. and Dixit, Anushri and Bodrova, Alexandra and
               others},
  booktitle = {CoRL},
  year      = {2023}
}

@article{lindemann2023safe,
  title     = {Safe Planning in Dynamic Environments Using Conformal
               Prediction},
  author    = {Lindemann, Lars and Cleaveland, Matthew and Shim, Gihyun and
               Pappas, George J.},
  journal   = {IEEE Robotics and Automation Letters},
  year      = {2023}
}

@article{bajcsy1988active,
  title     = {Active Perception},
  author    = {Bajcsy, Ruzena},
  journal   = {Proceedings of the IEEE},
  volume    = {76},
  number    = {8},
  year      = {1988}
}

@article{bajcsy2018revisiting,
  title     = {Revisiting Active Perception},
  author    = {Bajcsy, Ruzena and Aloimonos, Yiannis and
               Tsotsos, John K.},
  journal   = {Autonomous Robots},
  year      = {2018}
}

@article{howard1966information,
  title     = {Information Value Theory},
  author    = {Howard, Ronald A.},
  journal   = {IEEE Transactions on Systems Science and Cybernetics},
  volume    = {2},
  number    = {1},
  year      = {1966}
}

@inproceedings{lu2024activead,
  title     = {Active{AD}: Planning-Oriented Active Learning for End-to-End
               Autonomous Driving},
  author    = {Lu, Han and others},
  booktitle = {CVPR},
  year      = {2026}
}

@inproceedings{ge2023metabev,
  title     = {Meta{BEV}: Solving Sensor Failures for {BEV} Detection and
               Map Segmentation},
  author    = {Ge, Chongjian and Chen, Junsong and Xie, Enze and others},
  booktitle = {ICCV},
  year      = {2023}
}

@misc{xie2024robobev,
  title     = {Benchmarking and Improving Bird's Eye View Perception
               Robustness in Autonomous Driving},
  author    = {Xie, Shaoyuan and Kong, Lingdong and others},
  howpublished = {arXiv:2405.17426},
  year      = {2024}
}

@misc{graves2016adaptive,
  title     = {Adaptive Computation Time for Recurrent Neural Networks},
  author    = {Graves, Alex},
  howpublished = {arXiv:1603.08983},
  year      = {2016}
}

@inproceedings{snell2025scaling,
  title     = {Scaling {LLM} Test-Time Compute Optimally Can Be More
               Effective than Scaling Model Parameters},
  author    = {Snell, Charlie and Lee, Jaehoon and Xu, Kelvin and Kumar,
               Aviral},
  booktitle = {ICLR},
  year      = {2025}
}

@misc{kwok2025robomonkey,
  title     = {Robo{M}onkey: Scaling Test-Time Sampling and Verification
               for Vision-Language-Action Models},
  author    = {Kwok, Jacky and others},
  howpublished = {arXiv:2506.17811},
  year      = {2025}
}

@misc{jang2025verifierfree,
  title     = {Verifier-Free Test-Time Sampling for Vision Language Action
               Models},
  author    = {Jang, Suhyeok and Kim, Dongyoung and Kim, Changyeon and
               Kim, Youngsuk and Shin, Jinwoo},
  howpublished = {arXiv:2510.05681},
  year      = {2025}
}

@inproceedings{turpin2023language,
  title     = {Language Models Don't Always Say What They Think:
               Unfaithful Explanations in Chain-of-Thought Prompting},
  author    = {Turpin, Miles and Michael, Julian and Perez, Ethan and
               Bowman, Samuel R.},
  booktitle = {NeurIPS},
  year      = {2023}
}

@misc{lanham2023measuring,
  title     = {Measuring Faithfulness in Chain-of-Thought Reasoning},
  author    = {Lanham, Tamera and others},
  howpublished = {arXiv:2307.13702},
  year      = {2023}
}

\clearpage
\appendix
\section{Mining and frame selection}
\label{app:mining}

\paragraph{Catalog.} For every validation clip we intersect the
ego-motion log with the camera-footage window and tabulate candidate
decision moments $t_0$ on a fixed grid, requiring 6.4\,s of future and
1.5\,s of history inside the clip. Per candidate we record ego speed and
the future lateral displacements $|y_{3s}|$ and $|y_{6s}|$ in the
frame's own heading coordinates, labels derived purely from
\emph{future} ego motion, never from model output.

\paragraph{Strata.} Moving frames are partitioned into four disjoint
strata: \emph{turning} ($|y_{3s}|{>}4$\,m), \emph{pre-turn}
($|y_{3s}|{<}2$\,m and $|y_{6s}|{>}5$\,m: the turn is coming but the
kinematics do not show it), \emph{mild curve} ($|y_{3s}|\in[2,4]$\,m),
and \emph{straight} (the rest). The strata partition the moving
population, so the natural-mix reweighting in Table~\ref{tab:headline}
is well defined (shares \naturalShares\%).

\paragraph{Selection.} Within a stratum we enforce a $\geq$2\,s gap
between selected moments of the same clip (greedy by time), shuffle
deterministically (fixed plan seed), and apply the smallest per-clip cap
from $\{2,3,4,6,10\}$ that still reaches the stratum target: breadth
over depth, so no clip dominates a stratum. The plan is a pure function
of the catalog and the seed; shards partition it, and reruns resume from
the archived rows.

\paragraph{Provenance.} We evaluate on the dataset's published
validation clips. The paper's claims are paired within-model contrasts
on identical frames (degraded vs.\ restored) plus threshold transfer
across held-out \emph{clips}, so they do not depend on these clips being
absent from the model's training mix; the design needs the model to be
healthy on them, which the margin over the constant-velocity baseline
establishes directly (Table~\ref{tab:headline}).

\paragraph{DiffusionDrive.} The NAVSIM arm mirrors this with the
devkit's raw frame dictionaries: scenes need $\geq$12 frames (4 history,
8 future at 2\,Hz), future poses are rotated into the current ego frame,
and strata are \emph{commanded turn} (the route command),
\emph{unannounced turn} ($|y_{4s}|{>}2$\,m under a straight command),
and \emph{straight}, with a per-log cap of 8 and the same fixed seed.

\section{The instruction experiments in full}
\label{app:ask}

\paragraph{Design.} Instructions are oracle route sentences derived from
future ego motion (e.g.\ ``Turn left at the intersection.''), injected
through the model's navigation-text channel. Conditions are \emph{none}
/ \emph{correct} / \emph{wrong} (the opposite direction); straight
frames get ``Continue straight.''\ as correct and a turn instruction as
wrong (a spurious-compliance probe). Before any rollout the harness
tokenizes one frame with and without navigation text and aborts if the
token ids are identical, so a dead prompt channel cannot masquerade as
a null result. Experiment~1 runs \nAskNav{} committed-turn/straight
frames on the degraded rig; Experiment~2 runs \nAskPreturn{}
\emph{pre-turn} frames, where intent is genuinely absent from the
kinematics and an instruction carries real information, under five cells
(\degr{} none/correct/wrong, \full{} none/correct); Experiment~3 adds
the missing \full{}+wrong control on the same frames. All scoring is split-half
committed, as in the main text; deltas are (none $-$ condition), so
positive means the instruction helped; CIs are clip-clustered.

\begin{table}[h]
  \centering\small
  \setlength{\tabcolsep}{4pt}
  \begin{tabular}{lccccc}
    \toprule
    stratum & $n$ & none & correct & wrong & $\Delta$correct \\
    \midrule
    turning  & \nAskTurn     & \askTurnNone & \askTurnCorr &
    \askTurnWrong & \askTurnDCorr{} [\askTurnDCorrLo,\,\askTurnDCorrHi] \\
    straight & \nAskStraight & \askStraightNone & \askStraightCorr &
    \askStraightWrong &
    \askStraightDCorr{} [\askStraightDCorrLo,\,\askStraightDCorrHi] \\
    \bottomrule
  \end{tabular}
  \caption{\textbf{Committed turns and straights} (degraded rig, 1--3\,s
  ADE, m). No cell shows a benefit from a correct instruction mid-turn:
  the 1.5\,s ego history already betrays the intent, and what the
  half-blind model lacks there is perception.}
  \label{tab:ask_nav}
\end{table}

\begin{table}[h]
  \centering\small
  \begin{tabular}{lccc}
    \toprule
    rig & none & correct & wrong \\
    \midrule
    \degr{} & \pAskLateCOneNone & \pAskLateCOneCorr & \pAskLateCOneWrong \\
    \full{} & \pAskLateCFourNone & \pAskLateCFourCorr & \pAskLateCFourWrong \\
    \bottomrule
  \end{tabular}
  \caption{\textbf{Pre-turn frames, late-window ADE (m)} across the full
  grid of rig $\times$ instruction.}
  \label{tab:ask_grid}
\end{table}

\begin{table}[h]
  \centering\small
  \begin{tabular}{lc}
    \toprule
    delta (positive = instruction helped) & value [95\% CI] \\
    \midrule
    \full{}, correct
      & \pAskDCorrCFour{} [\pAskDCorrCFourLo,\,\pAskDCorrCFourHi] \\
    \full{}, \emph{wrong}
      & \pAskDWrongCFour{} [\pAskDWrongCFourLo,\,\pAskDWrongCFourHi] \\
    \degr{}, correct
      & \pAskDCorrCOne{} [\pAskDCorrCOneLo,\,\pAskDCorrCOneHi] \\
    \degr{}, wrong
      & \pAskDWrongCOne{} [\pAskDWrongCOneLo,\,\pAskDWrongCOneHi] \\
    \midrule
    endpoint $|\Delta y|$ vs.\ none, correct & \askAliveCorr{}\,m \\
    endpoint $|\Delta y|$ vs.\ none, wrong   & \askAliveWrong{}\,m \\
    \bottomrule
  \end{tabular}
  \caption{\textbf{The controls.} The wrong instruction improves the
  late window about as much as the correct one (the conditioning
  artifact of Sec.~\ref{sec:ask}), while the endpoint-shift rows confirm
  the channel was wired: both instructions move the committed endpoint
  by nearly a metre; the \emph{content} is what goes unused.}
  \label{tab:ask_controls}
\end{table}

\paragraph{Signed compliance.} The direct test of content use is the
\emph{signed} endpoint shift: relative to no instruction, how far the
committed endpoint moves toward the ground-truth turn side (positive =
toward). Steering by the instruction's content predicts opposite signs
for correct and wrong; a conditioning artifact predicts the same sign.
With the full rig, the correct instruction moves the endpoint
\askPullCorrCFour{}\,m [\askPullCorrCFourLo, \askPullCorrCFourHi] and
the wrong instruction \askPullWrongCFour{}\,m [\askPullWrongCFourLo,
\askPullWrongCFourHi]; on the degraded rig the values are
\askPullCorrCOne{}\,m [\askPullCorrCOneLo, \askPullCorrCOneHi] and
\askPullWrongCOne{}\,m [\askPullWrongCOneLo, \askPullWrongCOneHi].
Sanity guards for this channel ran before any rollout: the harness
tokenizes a frame with and without navigation text and aborts on
identical token ids, and the two instruction conditions are built by
independent code paths in the two experiments.

\paragraph{Release-format replication.} The plain-sentence cells above
use a format the release does not demonstrate: its navigation samples
are metric (``Turn left in 11\,m''), its canonical no-nav baseline keeps
the prompt scaffold with an empty route span, and it ships a
direction-swap utility for exactly this comparison. We therefore reran
the pre-turn grid under that configuration (same frames and seeds;
per-frame distances estimated from ground-truth arclength, median
\navMedianDistCFour{}\,m). Full rig: the empty scaffold itself changes
nothing (\askWrapperCFour{}\,m [\askWrapperCFourLo, \askWrapperCFourHi]
vs.\ the bare baseline), a correct in-format instruction pulls the
endpoint \askMetPullCorrCFour{}\,m [\askMetPullCorrCFourLo,
\askMetPullCorrCFourHi] toward the ground-truth side while a wrong one
pulls \askMetPullWrongCFour{}\,m [\askMetPullWrongCFourLo,
\askMetPullWrongCFourHi]; the paired per-frame pull difference is
\askMetPullDiffCFour{}\,m [\askMetPullDiffCFourLo,
\askMetPullDiffCFourHi] and the error gap is \askMetContentCFour{}\,m
[\askMetContentCFourLo, \askMetContentCFourHi].
Half-blind rig: no condition helps (correct \askMetCorrCOne{}\,m
[\askMetCorrCOneLo, \askMetCorrCOneHi]; wrong \askMetWrongCOne{}\,m
[\askMetWrongCOneLo, \askMetWrongCOneHi]), though correct still steers
(\askMetPullCorrCOne{}\,m [\askMetPullCorrCOneLo,
\askMetPullCorrCOneHi]; paired difference \askMetPullDiffCOne{}\,m
[\askMetPullDiffCOneLo, \askMetPullDiffCOneHi]). The chain-of-causation traces echo a wrong
instruction's direction in only \cocInstrWrongCFour\% of rollouts
(vs.\ \cocGtWrongCFour\% for the ground-truth direction) while the
trajectory still drifts toward it: the action channel obeys more than
the reasoning text admits. A caveat applies to all pre-turn cells:
frames are mined kinematically, so we cannot guarantee a physically
drivable branch in the instructed wrong direction at every scene;
road geometry overriding an undrivable instruction and ignoring its
content are both consistent with regime~(ii), and the release-format
cells plus the trace analysis are what separate them.

\section{Audit details}
\label{app:audit}

\paragraph{Matched null (Alpamayo).} Per frame and condition we fit a
Gaussian to the model's own $K$ sampled trajectories, anisotropic so
that the fitted endpoint covariance reproduces each frame's dominant
spread direction (median endpoint eigenvalue ratio 4--15$\times$), and
replay
the exact best-of-$K$-vs-committed computation on synthetic sample sets
drawn from it. The share of the real gap the null reproduces is the
headline of Table~\ref{tab:audit}; an \emph{isotropic} null of matched
total variance explains less, which is why the anisotropy matters. The
Gaussian family also makes the audit conservative: a richer
spread-matched null (heavier tails, mixtures) can only reproduce more of
the gap, so the reported shares are lower bounds on the
order-statistics component.

\paragraph{Multimodality test.} A frame counts as multimodal if a
per-axis split test on the sample endpoints beats a Monte-Carlo null
built from matched unimodal Gaussians at the 1\% level. The oracle-mode
analysis groups samples by that split and lets an oracle pick the best
group \emph{before} scoring, an upper bound on what mode selection
could ever contribute.

\paragraph{DiffusionDrive replication.} On the archived NAVSIM samples
the null is a full-covariance Gaussian in the flattened trajectory space
(8 poses $\times$ 2 coordinates), matched per scene to the 16 samples'
mean and covariance, so temporal correlation, not just endpoint
anisotropy, is preserved. We replay committed-mean-vs-best-of-16 on
synthetic sets, and report the log-clustered ratio of summed gaps:
\auditNullShareNolidarDD\% camera-only (real gap
\auditGapNolidarDD{}\,m), \auditNullShareFullDD\% full input (real gap
\auditGapFullDD{}\,m). The estimator was validated on planted worlds:
it reads $\approx$100\% when samples \emph{are} Gaussian around a
biased center, and measurably less when a far-off ``lucky sample'' is
planted, the structure best-of-$K$ rewards and a Gaussian cannot
represent.

\begin{figure*}[t]
  \centering
  \includegraphics[width=\textwidth]{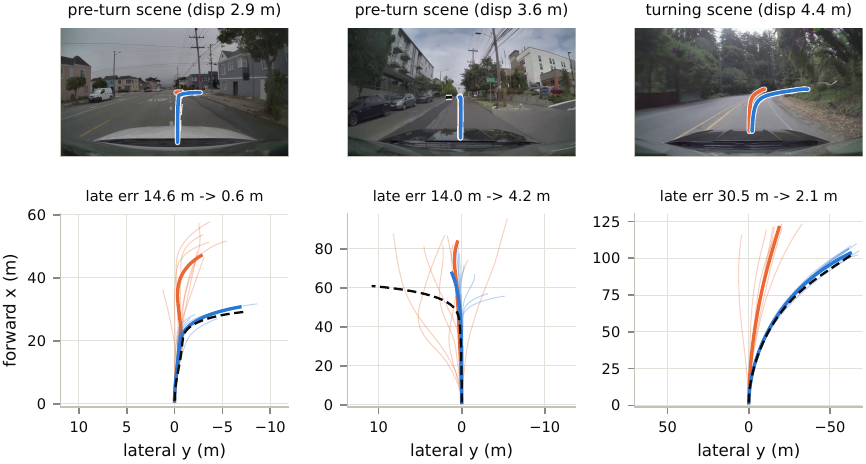}
  \caption{\textbf{Further scenes.} Camera view with projected committed
  plans (top; degraded orange, full rig blue, driven path dashed) and
  the corresponding bird's-eye views with both sample fans (bottom;
  axes scaled per scene).}
  \label{fig:gallery}
\end{figure*}
\section{Qualitative examples}
\label{app:qual}
Figure~\ref{fig:gallery} collects three further scenes, two pre-turn
and one committed turn: the degraded model's camera view with both
committed plans projected in, above the corresponding bird's-eye views
with both sample fans.

\section{Reproducibility}
\label{app:repro}

\paragraph{Decoding.} All Alpamayo runs use the model's shipped
decoding configuration (nucleus sampling with top-$p$ 0.98,
temperature 0.6, bounded reasoning length, fixed global seed) and
$K{=}16$ samples per frame and condition, split 8/8 into trigger and
committed halves.
DiffusionDrive samples are $K{=}16$ fresh noise draws through the
truncated-diffusion head in one batched forward, official checkpoint,
PyTorch 2.0.1/cu117, \texttt{diffusers} 0.29.2.

\paragraph{Cost.} One A100 80\,GB serves every run. $K{=}16$ Alpamayo
inference costs \wallOne{}\,s per frame on the degraded rig and
\wallFour{}\,s on the full rig (vs.\ 1.4\,s at $K{=}1$):
the dose arms sit between (\wallTwo{} and \wallThree{}\,s). The full
$n{=}\nFrames{}\times 2$ conditions run fits in a few GPU-hours;
DiffusionDrive's \nDD{} scenes $\times$ 3 conditions take minutes.

\paragraph{Archived samples.} Every sampled trajectory, ground truth,
anchor-mode set and classifier logit is archived (compressed
\texttt{npz} per shard), so every number, figure and macro in this
paper regenerates on a CPU without touching a GPU; the paper inputs no
hand-typed statistics (macros are emitted by the analysis scripts;
audit literals are tagged in source).

\paragraph{Synthetic validation.} Each analysis script ships a
\texttt{--selftest} that builds a synthetic world with planted ground
truth (planted correlations, planted dose directions in \emph{both}
orientations, planted conditioning artifacts with both signs, planted
Gaussian and non-Gaussian sample sets) and asserts the pipeline
recovers what was planted before it is allowed to touch model outputs.
Figures, macros and references are cross-checked mechanically against
the manuscript.

\end{document}